\documentclass[review]{elsarticle}
\usepackage{setspace}
\usepackage{newtxmath}
\usepackage{adjustbox}
\usepackage{array}
\usepackage{booktabs} 
\usepackage{threeparttable}
\usepackage[usenames,dvipsnames]{color}
\usepackage{float}
\usepackage{algorithm}
\usepackage{algpseudocode}
\usepackage{caption}
\usepackage{xr}
\usepackage{multirow}
\usepackage[numbers,sort&compress]{natbib}

\biboptions{numbers,sort&compress}
\journal{Manufacturing Letters}

\title{Federated learning of 3D point clouds for geometric qualification of gears}

\author[add2]{Juliana Tu} 
\ead{tuj@umich.edu}

\author[add1]{Yujing Yang} 
\ead{yujingy@umich.edu}

\author[add1]{Ruo-Syuan Mei} 
\ead{rsmei@umich.edu}

\author[add1]{Chenhui Shao\corref{mycorrespondingauthor}}
\cortext[mycorrespondingauthor]{Corresponding author: Chenhui Shao (chshao@umich.edu).}
\ead{chshao@umich.edu}

\address[add2]{Department of Statistics, University of Michigan, Ann Arbor, MI 48109, United States}
\address[add1]{Department of Mechanical Engineering, University of Michigan, Ann Arbor, MI 48109, United States}

\begin{document}
\begin{abstract}

Geometric accuracy is critical to the functionality, reliability, and safety of manufactured components, making measurement-based part qualification a fundamental task in modern manufacturing. While deep learning-based analysis of three-dimensional (3D) point cloud data can achieve high accuracy on quality inspection tasks, its effectiveness depends on access to sufficient labeled training data. However, such data are often distributed across factories and are difficult to aggregate centrally due to privacy and proprietary constraints and the large file sizes of 3D point clouds. In this work, we investigate federated learning (FL) as a privacy-preserving and data-efficient framework for collaborative model training across distributed manufacturing environments. A PointNet++-based model is trained under centralized, federated, and individual (per-factory) learning and evaluated on three gear designs and four quality classes from the synthetic MFGNet-Gear dataset. Three case studies examine FL performance under data fragmentation, data scarcity, and design heterogeneity. When a fixed pool of 1,620 parts is fragmented across 3 to 45 factories, FL accuracy remains between approximately 70\% and 76\%, close to centralized learning, whereas individual learning accuracy drops to approximately 55\% at 45 factories. With three factories, FL accuracy increases from approximately 48\% to 73\% as local training data grow from 12 to 192 parts per factory. Under design heterogeneity, design-specific federations improve average accuracy over individual learning by 1.2 percentage points, whereas a single global federation reduces it by 0.3 percentage points, suggesting that part design similarity should be considered when organizing federated collaborations. These findings inform the deployment of scalable, privacy-preserving learning systems for quality control in distributed manufacturing environments.

\end{abstract}
\maketitle

\section{Introduction}\label{sec:intro}
Three-dimensional (3D) metrology data are widely used for quality inspection and part qualification in manufacturing \cite{yang2021data, yang2022jms}. Acquired with structured-light scanners \cite{jacobs2023ml, wang2021ijamt}, laser profilometers \cite{chen2021vpp, song2022measurement}, and coordinate measuring machines \cite{mehta2024jms}, they support surface measurement and monitoring~\cite{suriano2015progressive, dong2025fine} and geometric accuracy prediction and improvement in additive manufacturing~\cite{yang2022hierarchical, yang2022machine, jia2024hybrid}. 3D point clouds capture part geometry, including dimensional deviations, surface features, and shape conformity, and unlike two-dimensional (2D) images they preserve depth and spatial relationships \cite{mei2024ml, yue2023jmse, yang2023jmse}.  They have been used for surface anomaly detection and in-process qualification in additive manufacturing~\cite{yang2024ml, wang2026jcise, ma2026rescloud, wang2026nonparametric}, geometric defect detection in gears~\cite{mei2024ml, yue2023jmse} and free-form fabricated surfaces~\cite{tao2023iise, tao2025iise}, in-situ monitoring of weld bead geometry~\cite{chen2021vpp, song2022measurement}, and quality assessment of lattice structures and metamaterials~\cite{yang2022jms, yang2023jmse}.

Deploying point cloud-based part qualification in production is difficult for three reasons. First, point clouds are hard to learn from. A part scan may contain hundreds of thousands of unordered points, while defects often occupy a small portion of the surface, so subtle geometric defects are difficult to distinguish from nominal geometry \cite{yue2023jmse, yang2024ml, ma2025point}.  Second, labeled 3D training data are expensive and slow to collect, and individual facilities rarely have datasets large and diverse enough to train robust deep learning models \cite{wang2026jcise, mei2026jmsreview, mehta2022jms, eslaminia2024jms}.  Even a fully operational factory may accumulate few labeled defective examples over months of production \cite{mei2024ml, yang2023jmse}.  Transfer learning~\cite{zhu2024jim, peres2023access}, data augmentation~\cite{jain2022jim, farady2023jim}, and synthetic data generation~\cite{li2021matdes, mei2026ieeedata} help, but they require additional domain expertise and do not resolve the shortage of real labeled data~\cite{wang2026jcise, mei2026jmsreview}.  Third, pooling data from multiple factories at a central site is often impractical.  One barrier is privacy.  Manufacturers are often reluctant to share, or legally prohibited from sharing, raw scans that may reveal process parameters, design specifications, or competitive intelligence \cite{mehta2024jms, mehta2022jms, wang2022ieee}.  In supply chains, data sharing across competing facilities is further restricted by business considerations, contractual obligations, and, in some cases, data protection regulations~\cite{peres2023access, kuo2024jcise}.  The other barrier is data volume.  A single high-resolution scan can contain hundreds of thousands to millions of points, so transferring and storing raw point clouds from many factories requires substantial communication and storage resources~\cite{ma2025point}.  Each site therefore trains on a narrow slice of the overall data distribution, which limits model robustness and generalization~\cite{eslaminia2024jms, mehta2023jms}.

These challenges call for a learning framework that uses data distributed across factories without centralized pooling, tolerates small local training sets, and respects each participant's privacy and proprietary constraints.  Federated learning (FL) trains models collaboratively across distributed data sources while raw data stay in each participant's local environment \cite{mehta2022jms, wang2022ieee, mcmahan2017aistats}.  In the framework introduced by McMahan \textit{et al.} \cite{mcmahan2017aistats}, each client trains a local model on its own data and periodically sends model updates, not raw data, to a central server.  The server aggregates the updates, for example by Federated Averaging (FedAvg), into a global model that is redistributed to all clients.  This design suits settings where privacy, proprietary concerns, or data scale make centralized training infeasible.  In manufacturing, FL addresses two constraints that otherwise conflict: data scarcity at individual facilities and the impossibility of pooling sensitive data across competitors \cite{mehta2022jms}.  It has been applied to image-based inspection \cite{mehta2022jms, eslaminia2024jms}, time-series condition monitoring \cite{mehta2023jms, russell2023jms}, and part dimension prediction and qualification \cite{mehta2024jms}.

Three main research gaps remain.  First, manufacturing FL studies have focused predominantly on 2D image data~\cite{mehta2022jms, peres2023access, tang2024rcim, hegiste2023arxiv} or low-dimensional sensor time series~\cite{eslaminia2024jms, mehta2023jms, russell2023jms, sun2024tim}.  To the best of our knowledge, none has applied FL to high-dimensional, unstructured point cloud data for geometric part qualification.  Second, deep learning on 3D point clouds has been studied for single-factory settings~\cite{mei2024ml, yue2023jmse, yang2023jmse, yang2024ml}, but no prior work has systematically evaluated FL when point cloud data are fragmented across a growing number of sites, each holding fewer samples, as is common in practice.  Such fragmentation degrades FL model quality in other manufacturing domains~\cite{kuo2024jcise, mehta2023jms}, but its effect on high-dimensional geometric data is unknown.  Third, it is unclear how collaboration should be organized when factories produce geometrically distinct part designs.  Clustered and personalized FL studies show that grouping clients by data similarity can substantially outperform a single global federation when client data distributions are heterogeneous~\cite{mehta2023jms, sun2024tmc}, but whether such grouping benefits point cloud-based quality classification across different part geometries has not been investigated.

This paper addresses these gaps with a systematic empirical evaluation of FL for 3D point cloud-based part qualification, using three gear designs and four quality classes from the synthetic MFGNet-Gear dataset \cite{mei2024ml,mei2026ieeedata}.  We benchmark centralized, individual, and federated (FedAvg) learning with a PointNet++ backbone \cite{mei2024ml, qi2017neurips} under data fragmentation, data scarcity, and design heterogeneity.  When a fixed pool of 1,620 parts is fragmented across 3 to 45 factories, FL accuracy stays between approximately 70\% and 76\%, close to centralized learning, whereas individual learning accuracy drops to approximately 55\% at 45 factories.  With three factories, FL accuracy increases from approximately 48\% to 73\% as local training data grow from 12 to 192 parts per factory.  Under design heterogeneity, design-specific federations improve average accuracy over individual learning by 1.2 percentage points, whereas a single global federation reduces it by 0.3 percentage points.

The main contributions are as follows:
\begin{itemize}
  \item We evaluate FL on high-dimensional, unstructured 3D point cloud data for manufacturing quality classification, whereas prior manufacturing FL studies use 2D images or low-dimensional sensor data.

  \item FL performance is characterized under data fragmentation across factories, limited local training data, and geometric design heterogeneity, showing when, and by how much, FL benefits geometric part qualification.

  \item We show that design-specific sub-federations can outperform a single global federation under design heterogeneity, so more collaboration does not necessarily yield better performance in multi-design deployments.
\end{itemize}

The remainder of this paper is organized as follows.  Section~\ref{sec:method} describes the problem formulation, dataset, classification model, and FL framework.  Section~\ref{case-studies} presents the three case studies and discusses the results.  Section~\ref{conclusion} concludes the paper and outlines future work.

\section{Methodology} \label{sec:method}
\subsection{Problem formulation}

This study considers a multi-factory manufacturing setting in which $M$ geographically distributed factories each produce gear parts and collect local 3D point cloud data. Let $\mathcal{D}_i = \{(\mathbf{X}_j, y_j)\}_{j=1}^{N_i}$ denote the local training dataset of factory $i$, containing $N_i$ parts, where $\mathbf{X}_j \in \mathbb{R}^{P \times 3}$ is the point cloud of the $j$-th part (with $P = 8{,}192$ points per part after resampling) and $y_j \in \{1, 2, 3, 4\}$ is its quality class label corresponding to one of four categories: good, pitting, tooth wear, and tooth root breakage. The raw datasets $\{\mathcal{D}_i\}_{i=1}^{M}$ are not shared across factories due to data privacy and proprietary constraints.

\begin{figure}
    \centering
    \includegraphics[width=0.7\linewidth]{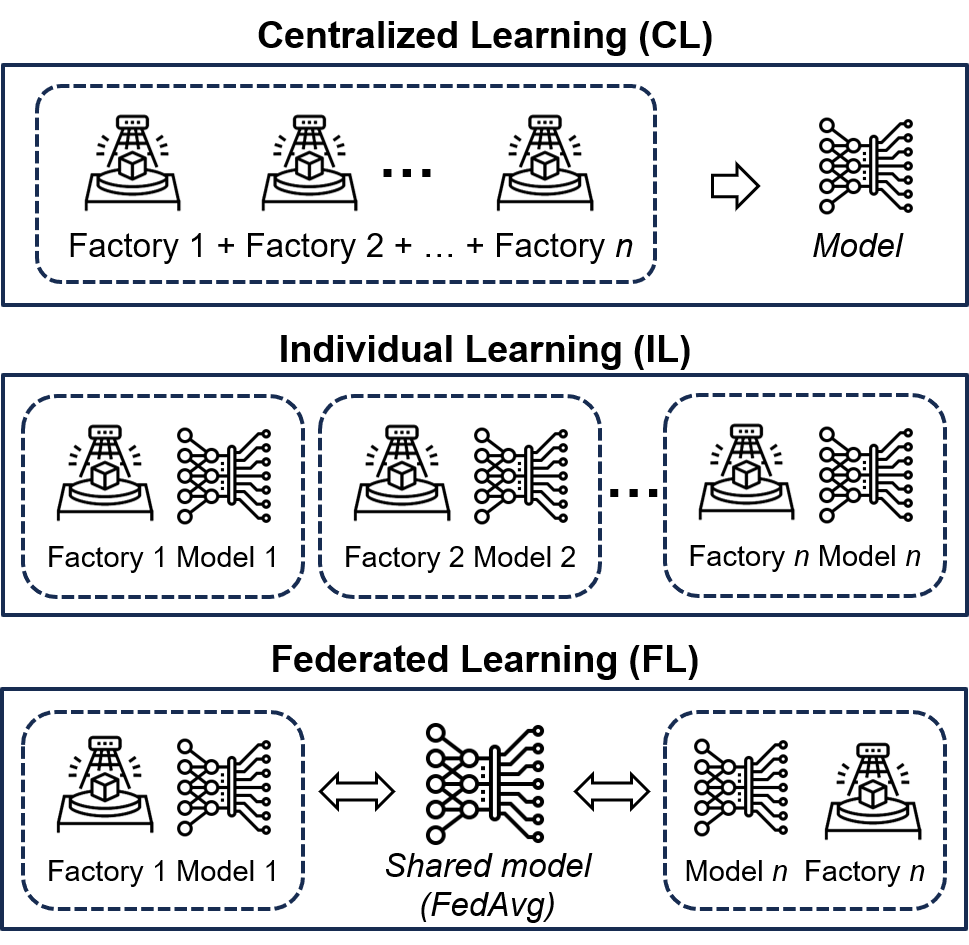}
    \caption{Three learning frameworks for part qualification: CL pools data from all factories to train a single model; IL has each factory train its own model using local data; and FL collaboratively trains a shared model through FedAvg.}
    \label{fig:learning_frameworks}
\end{figure}

The goal is to train a shared quality classification model $f_{\boldsymbol{\theta}}: \mathbb{R}^{P \times 3} \rightarrow \{1,2,3,4\}$, parameterized by $\boldsymbol{\theta}$, that accurately predicts the quality class of an unseen part.  The model outputs class probabilities $p_{\boldsymbol{\theta}}(c \mid \mathbf{X})$, obtained by applying a softmax to the network logits, and predicts $f_{\boldsymbol{\theta}}(\mathbf{X}) = \arg\max_{c} \, p_{\boldsymbol{\theta}}(c \mid \mathbf{X})$. To evaluate the effect of distributed data on model performance, we benchmark three learning paradigms as illustrated in Figure~\ref{fig:learning_frameworks}. Centralized learning (CL) pools all data across factories and trains a single model, serving as the performance reference. Individual learning (IL) trains a separate model at each factory using only local data, serving as the no collaboration baseline. Federated learning (FL), the focus of this work, trains a shared model collaboratively across all factories via local gradient updates and server-side aggregation, without sharing raw data. All three paradigms use the same PointNet++ backbone to ensure a fair comparison.

\subsection{Dataset description}

We use the MFGNet-Gear dataset \cite{mei2026ieeedata}, a synthetic benchmark of 24,000 3D point cloud scans of gear parts spanning 12 designs and four quality classes: good (G0), pitting (P0), tooth wear (W0), and tooth root breakage (R0). The 12 gear designs vary in tooth count (20, 30, or 40) and inner diameter, with CAD models generated in SolidWorks 2021 using design tables and normally distributed perturbations of the continuous geometric parameters, with a standard deviation of $0.0254/3$~mm, yielding 48 unique design--quality combinations with 500 instances each. For each part, 100,000 points are uniformly sampled from the mesh surface. For model training, the point clouds are centered, normalized to a unit sphere, and resampled to 8,192 points with 3D coordinates $(x, y, z)$.

\begin{figure}
    \centering
    \includegraphics[width=1\linewidth]{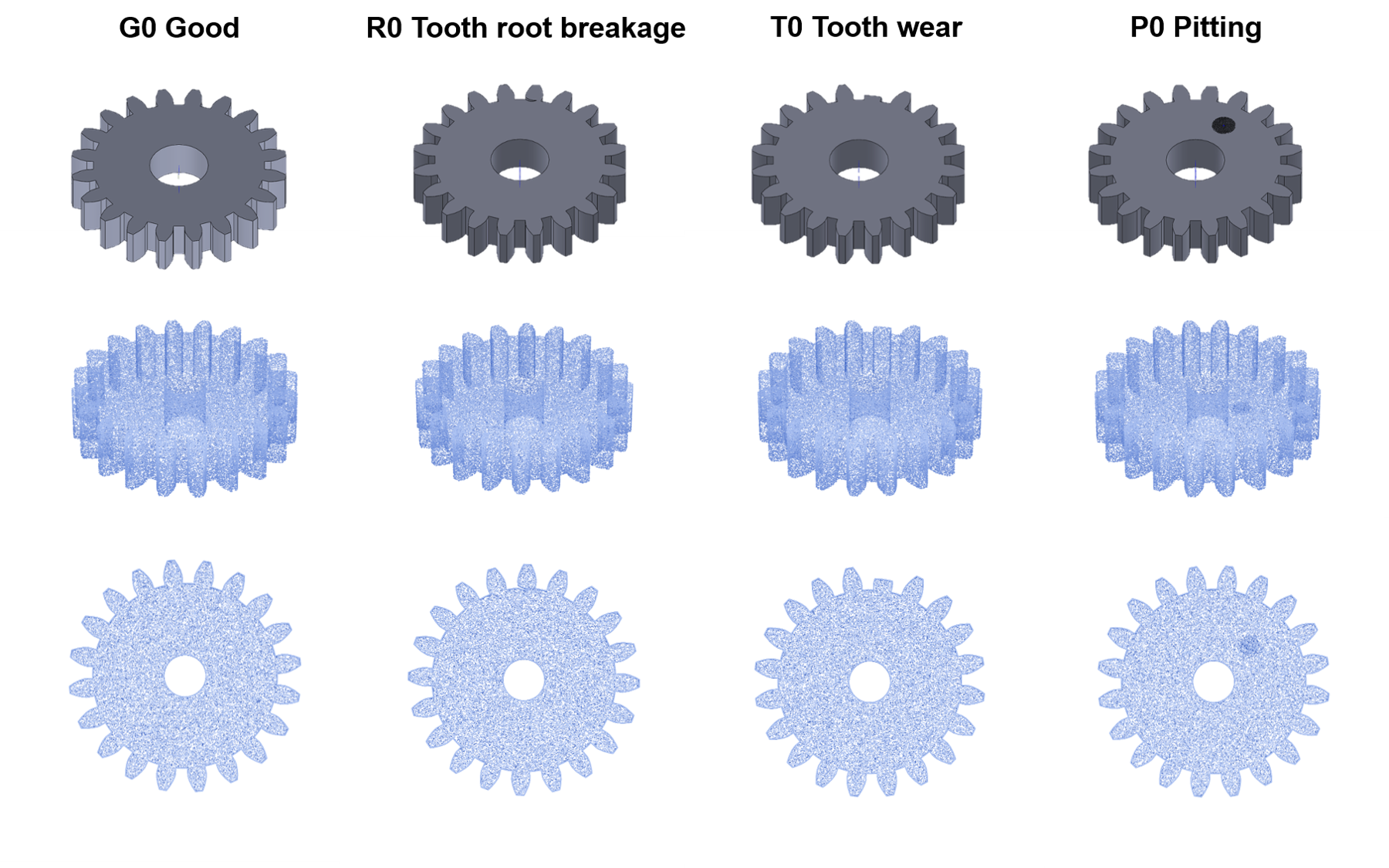}
    \caption{3D point cloud visualization of the four quality classes in the MFGNet-Gear dataset (design T20ID10): good (G0), tooth wear (W0), tooth root breakage (R0), and pitting (P0). Each point cloud contains 100,000 points uniformly sampled from the gear mesh surface. The top row shows the CAD model, the middle row shows a perspective view, and the bottom row shows a top-down view.}
    \label{fig:data_visualization}
\end{figure}

This work uses a subset of the MFGNet-Gear dataset spanning three gear designs from the T20 tooth-count family: T20ID10, T20ID15, and T20ID20, with inner diameters of 10, 15, and 20~mm, respectively. For each design, all four quality classes are included (as shown in Figure~\ref{fig:data_visualization}), with 500 instances per design--quality combination, yielding 2,000 instances per design and
6,000 instances in total across the three designs. Table~\ref{tab:data} summarizes the data used across the three case studies. Case 1 and Case 2 use only T20ID10 to isolate the effects of data fragmentation and data scarcity, respectively, while Case 3 introduces T20ID15 and T20ID20 to study the effect of design heterogeneity. For Cases 1 and 3, a random subset of 1,620 instances is drawn from the available pool for each design and distributed across factories. For Case 2, the number of training instances per factory varies across configurations; the total number of instances used is therefore configuration-dependent and reported separately in Section~\ref{sec:case2}. For all case studies, parts are randomly assigned to factories and split into 80\% for local training and 20\% for testing within each factory, stratified by quality class.

\begin{table*}[ht]
\centering
\captionsetup{skip=2pt}
\caption{Summary of data used across the three case studies.}
\label{tab:data}
\footnotesize
\setlength{\tabcolsep}{0pt}
\begin{tabular*}{\linewidth}{@{\extracolsep{\fill}}
  >{\raggedright\arraybackslash}p{0.32\linewidth}
  >{\raggedright\arraybackslash}p{0.31\linewidth}
  >{\raggedright\arraybackslash}p{0.18\linewidth}
  >{\raggedright\arraybackslash}p{0.13\linewidth}}
\hline
\textbf{Case study} &
\textbf{Gear design(s)} &
\textbf{Quality classes} &
\textbf{Total instances} \\
\hline
Case 1: Data fragmentation &
T20ID10 &
G0, P0, W0, R0 &
1,620 \\
Case 2: Data scarcity &
T20ID10 &
G0, P0, W0, R0 &
436--976 \\
Case 3a: Single-design factories &
T20ID10, T20ID15, T20ID20 &
G0, P0, W0, R0 &
1,620 \\
Case 3b: Multi-design factories &
T20ID10, T20ID15, T20ID20 &
G0, P0, W0, R0 &
1,620 \\
\hline
\end{tabular*}
\end{table*}

\begin{figure*}
    \centering
    \includegraphics[width=1\linewidth]{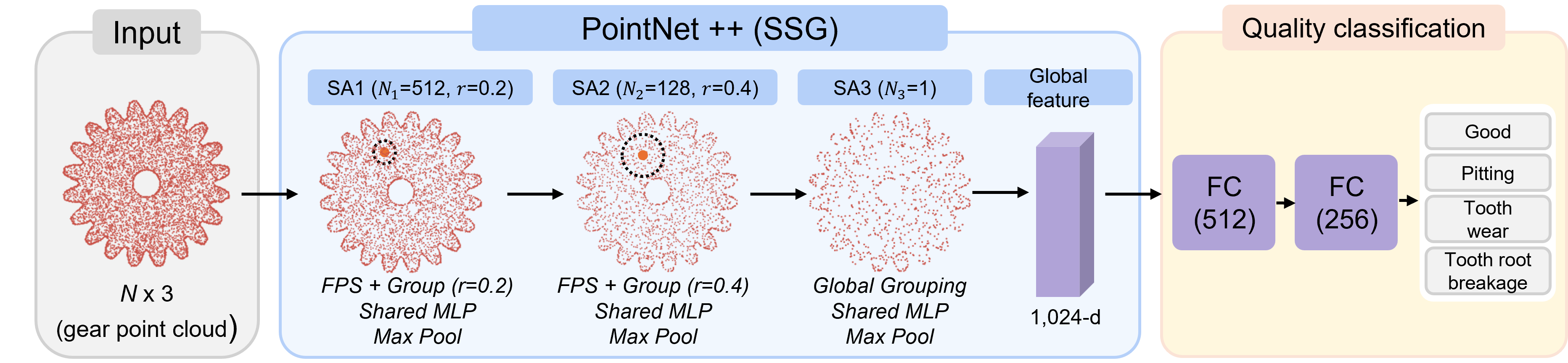}
    \caption{PointNet++ architecture for quality classification.}
    \label{fig:pointnet++}
\end{figure*}

\subsection{Deep learning model for 3D point cloud quality classification}

Part quality classification is performed using the PointNet++ model with single-scale grouping \cite{qi2017neurips}, following the point cloud-based inspection framework developed for gear defect detection by Mei \textit{et al.}\ \cite{mei2024ml}. PointNet++ processes raw, unordered point sets through a hierarchical feature learning scheme consisting of three set abstraction layers. The first two layers use farthest point sampling (FPS), ball-query grouping, and a shared multilayer perceptron (MLP) followed by max pooling, while the third layer aggregates features globally.

The first set abstraction layer applies FPS to select 512 representative centroids, groups neighboring points within a ball radius of 0.2, and extracts local geometric features using a shared MLP with layer widths $[64, 64, 128]$. The second set abstraction layer further reduces the point set to 128 centroids with a ball radius of 0.4, and applies a shared MLP with layer widths $[128, 128, 256]$ to capture features at a coarser scale. The third set abstraction layer aggregates the entire remaining point set into a single 1{,}024-dimensional global feature vector using a shared MLP with layer widths $[256, 512, 1024]$ and global max pooling. All MLP layers are followed by batch normalization and ReLU activation. The global feature vector is then passed through two fully connected layers with 512 and 256 neurons, each followed by batch normalization, ReLU, and dropout (rate 0.4), before a final classification layer produces four logits corresponding to the four quality classes: good (G0), pitting (P0), tooth wear (W0), and tooth root breakage (R0). The highest logit determines the predicted class. The input to the network consists of 8{,}192 points per part.

\subsection{Federated learning framework}

As shown in Figure~\ref{fig:learning_frameworks}, we evaluate three learning frameworks for 3D point cloud-based part qualification: CL, IL, and FL \cite{mehta2022jms}. For CL, point cloud data from all participating factories are pooled to train a single PointNet++ model, serving as a performance reference when data sharing is unrestricted. For IL, each factory trains its own PointNet++ model using only its locally available data, representing a no collaboration baseline. For FL, factories collaboratively train a shared PointNet++ model without exchanging raw point cloud data, preserving data privacy while enabling cross-factory knowledge transfer. To enable direct comparison of classification performance, all three frameworks use the same PointNet++ backbone and training configuration.

\begin{figure}
    \centering
    \includegraphics[width=0.6\linewidth]{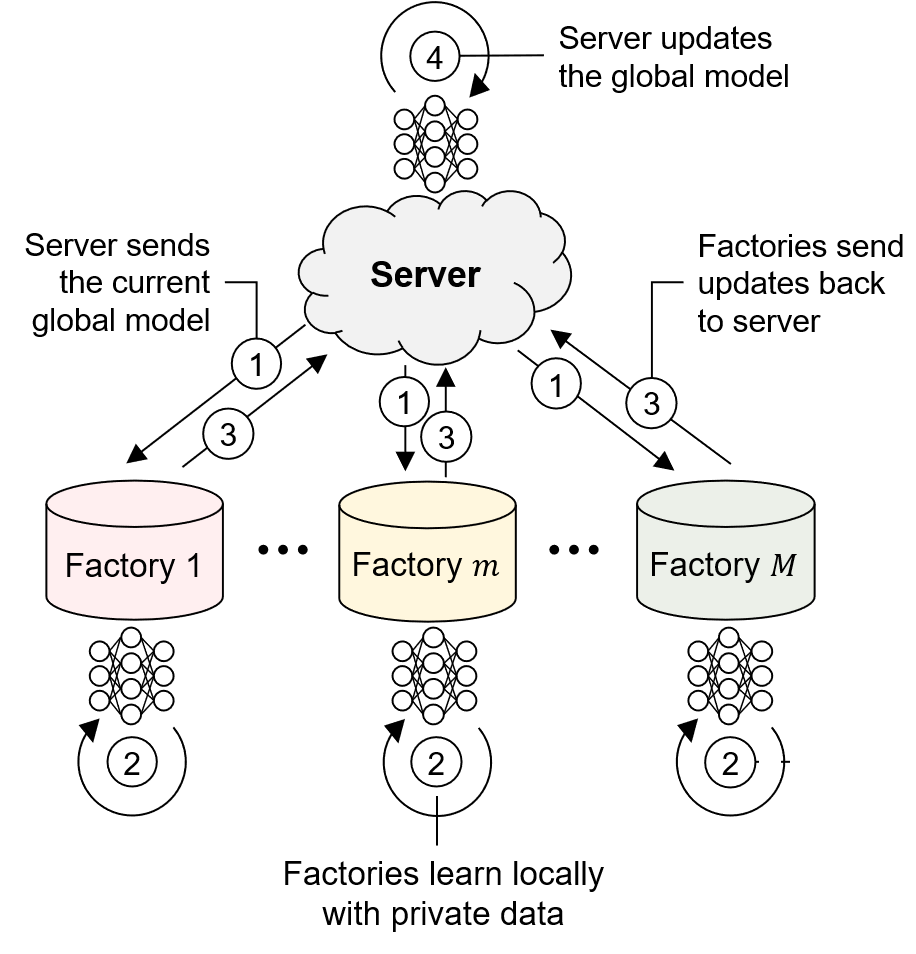}
    \caption{Federated learning framework for 3D point cloud-based part qualification. Each factory trains a local PointNet++ model using its own point cloud data. Updated model parameters are aggregated at a central server using FedAvg and redistributed to participating factories.}
    \label{fig:factory_fl}
\end{figure}

We implement the vanilla Federated Averaging (FedAvg) algorithm \cite{mcmahan2017aistats} as the FL framework in this study, following the protocol adopted in prior manufacturing FL studies \cite{mehta2024jms, mehta2022jms}. FedAvg operates through iterative communication rounds between a central server and $M$ participating factories. The complete procedure is described below and illustrated in Figure~\ref{fig:factory_fl}.

\textbf{Initialization.} The central server initializes a global model $\boldsymbol{\theta}^{(0)}$ and distributes it to all $M$ participating factories at the start of training.

\textbf{Local training.} At each communication round $t$, every factory $i$ receives the current global model parameters $\boldsymbol{\theta}^{(t)}$ from the central server and initializes its local model with these parameters. Factory $i$ then performs $E$ local training epochs on its local dataset $\mathcal{D}_i$ using the Adam optimizer, minimizing the local cross-entropy classification loss:
\begin{equation}
    \mathcal{L}_i(\boldsymbol{\theta}) =
    -\frac{1}{N_i} \sum_{j=1}^{N_i}
    \log p_{\boldsymbol{\theta}}(y_j \mid \mathbf{X}_j),
\end{equation}
where $p_{\boldsymbol{\theta}}(y_j \mid \mathbf{X}_j)$ is the predicted probability of the true class $y_j$ given the point cloud $\mathbf{X}_j$ under model parameters $\boldsymbol{\theta}$. After $E$ local epochs, factory $i$ obtains updated local parameters $\boldsymbol{\theta}_i^{(t+1)}$ and transmits them to the central server. Critically, only the model parameters are transmitted --- no raw point cloud data leave the factory's local environment at any stage.

\textbf{Global aggregation.} Upon receiving local parameter updates from all $M$ factories, the central server aggregates them into an updated global model using a weighted average proportional to each factory's dataset size \cite{mcmahan2017aistats}:
\begin{equation}
    \boldsymbol{\theta}^{(t+1)} =
    \sum_{i=1}^{M} \frac{N_i}{\sum_{k=1}^{M} N_k} \,
    \boldsymbol{\theta}_i^{(t+1)},
    \label{eq:fedavg}
\end{equation}
where $N_i = |\mathcal{D}_i|$ is the number of training parts at factory $i$. The updated global model $\boldsymbol{\theta}^{(t+1)}$ is then redistributed to all factories for the next round of local training.

\textbf{Termination and evaluation.} The above local training and global aggregation steps are repeated for $T$ communication rounds in total. The final global model $f_{\boldsymbol{\theta}^{(T)}}$ is evaluated on each factory's held-out test set to measure part qualification accuracy. Part qualification accuracy on the
test set serves as the primary evaluation metric throughout all case studies.

CL and IL can be viewed as two limiting cases of FedAvg. When all factory data are held by a single client ($M = 1$), FedAvg reduces to centralized training on the pooled dataset, with $T \times E$ total training epochs. When the server aggregation step is removed, so that each factory trains only on its own data, FedAvg reduces to individual learning. The three paradigms therefore share the same model architecture and training budget and differ only in whether, and how, model parameters are shared across factories. This makes CL and IL natural reference points for evaluating FL.

\section{Case Studies}
\label{case-studies}

\subsection{Experimental setting}

Using the MFGNet-Gear dataset, we conduct three case studies to investigate the effects of data fragmentation, data scarcity, and data heterogeneity on multiclass quality classification accuracy. Case 1 examines how FL performs when a fixed amount of point cloud data is distributed across an increasing number of factories. Case 2 evaluates FL performance under varying amounts of local training data. Case 3 considers factories producing different gear designs and investigates how collaboration structure affects classification accuracy.

For all case studies, models are trained using the Adam optimizer with a learning rate of 0.001 and a weight decay of 0.0001, without data augmentation. In Cases 1 and 3, the dataset is split into 80\% for training and 20\% for testing. In Case 2, 20\% of the data is reserved for testing, and progressively larger training subsets are drawn from the remaining 80\% while keeping the test set fixed across all runs.

For CL and IL, models are trained for 150 epochs. For FL, training consists of 50 communication rounds with 3 local epochs per round ($T = 50$, $E = 3$), yielding an equivalent of 150 total local epochs. Cases 1 and 3 use a batch size of 10. Case 2 uses a batch size of 4 to accommodate the small per-factory training sets. Classification accuracy on the held-out test set is the primary evaluation metric. To account for training variability, results are reported as the mean and standard deviation across factories or repeated runs.

\subsection{Case study 1: data fragmentation}

\begin{figure}
    \centering
    \includegraphics[width=0.7\linewidth]{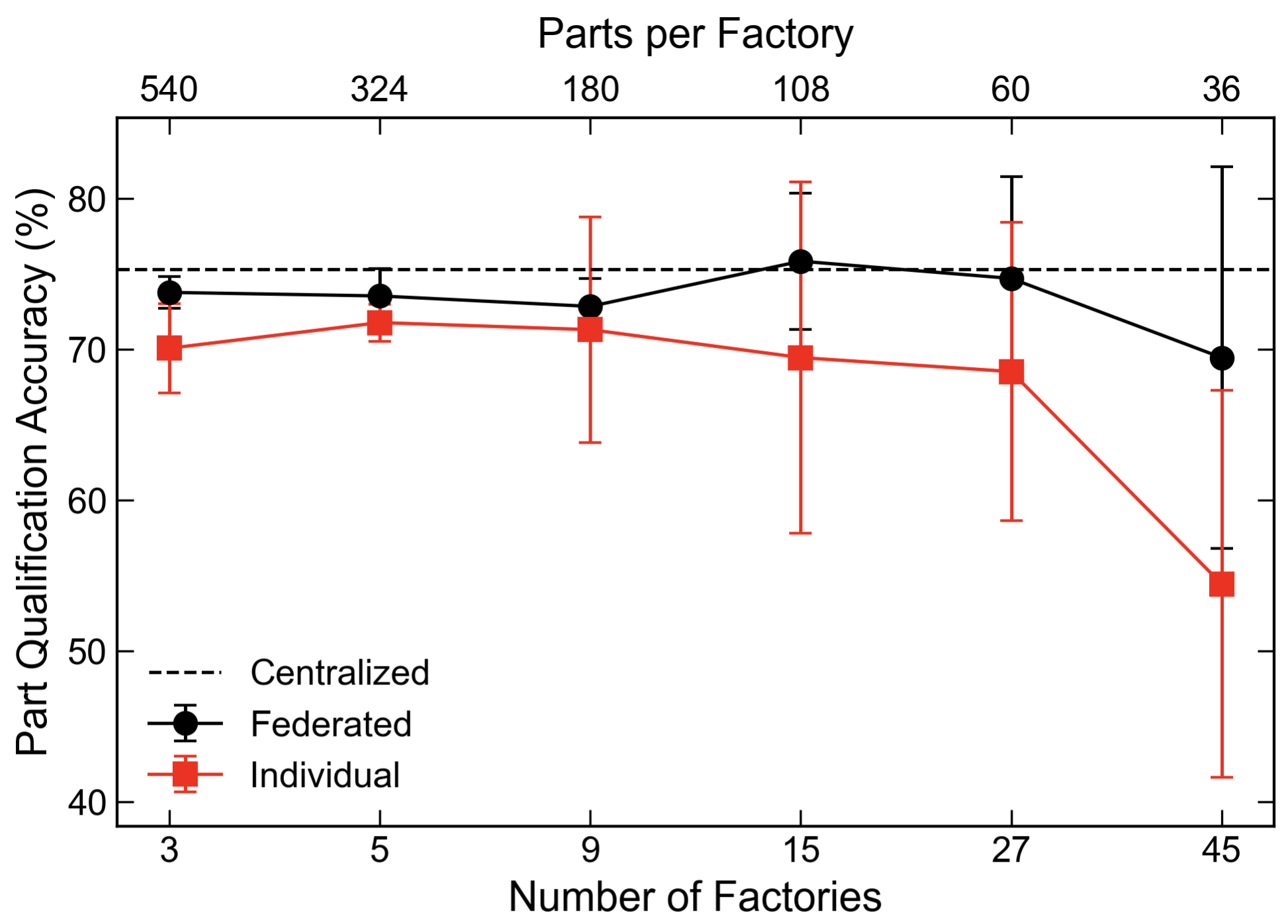}
    \caption{Part qualification accuracy of FL, IL, and CL for increasing numbers of factories ($M = 3, 5, 9, 15, 27, 45$) with a fixed total of 1,620 samples (design T20ID10). Error bars represent one standard deviation across factories. The dashed line indicates CL performance.}
    \label{fig:data_fragmentation}
\end{figure}

The first case study investigates how data fragmentation affects part qualification accuracy when multiple factories produce the same gear design. We select a fixed pool of 1,620 point clouds from the T20ID10 gear design, equally distributed across the four quality classes. The data are partitioned among $M \in \{3, 5, 9, 15, 27, 45\}$ factories, such that each factory receives $1{,}620/M$ gear parts. As the number of factories increases from $3$ to $45$, the number of parts per factory decreases from $540$ to $36$. Within each factory, parts are divided into 80\% for training and 20\% for testing. We compare FL, IL, and CL, where CL trains on the globally pooled data and serves as the performance reference.

Figure~\ref{fig:data_fragmentation} shows the classification accuracy of the three frameworks as data become increasingly fragmented across factories. FL accuracy remains stable and close to the CL benchmark across all configurations, ranging from approximately 73\% to 76\% for $M \leq 27$ before declining slightly to around 70\% at $M = 45$. By contrast, IL accuracy is relatively stable for small $M$ but deteriorates sharply as fragmentation increases, dropping to approximately 55\% at $M = 45$. The gap
between FL and IL widens considerably at high $M$, reaching approximately 15 percentage points at $M = 45$. These results demonstrate that FL's collaborative training structure effectively mitigates the accuracy loss associated with data fragmentation, without requiring any exchange of raw point cloud data.
 
\subsection{Case study 2: data scarcity}
\label{sec:case2}

\begin{figure}
    \centering
    \includegraphics[width=0.7\linewidth]{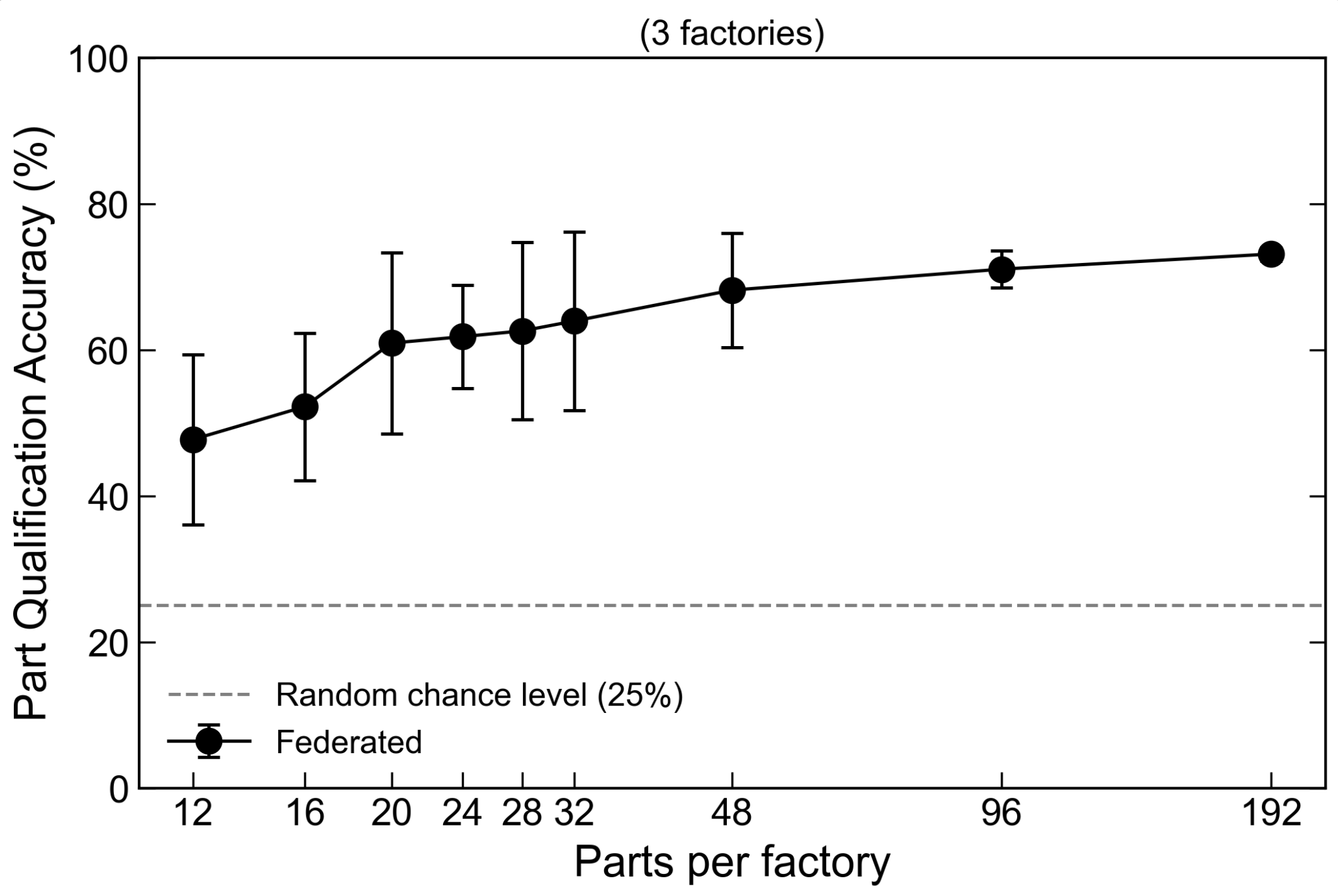}
    \caption{Part qualification accuracy of FL across three factories producing similar gear parts (design T20ID10) under varying numbers of training parts per factory. Error bars represent one standard deviation across 10 random seeds. The dashed line indicates random chance performance (25\%).}
    \label{fig:data_scarcity}
\end{figure}

The second case study examines how the availability of local training data affects FL part qualification performance. We consider three factories producing the same gear design (T20ID10) and vary the number of training gear parts per factory over 12, 16, 20, 24, 28, 32, 48, 96, 192. The training subsets are balanced across the four quality classes and constructed sequentially, such that smaller subsets are contained within larger ones. The same test sets, comprising 400 parts total across the three factories, are maintained across all configurations. Each configuration is repeated using 10 random seeds to assess training variability.

Figure~\ref{fig:data_scarcity} shows that FL classification accuracy increases with the number of training parts per factory, rising from approximately 48\% at 12 parts to 73\% at 192 parts. The rate of improvement is greatest at small training set sizes and diminishes as data become more plentiful, indicating diminishing returns beyond approximately 96 parts per factory. Accuracy variability across seeds is also higher at small training set sizes, suggesting that model performance becomes less consistent when local data are scarce. Nonetheless, FL exceeds the 25\% random chance baseline across all configurations, including the most data-scarce setting of 12 parts per factory. These results show that FL can learn from limited local point cloud data, although both classification accuracy and consistency benefit substantially from larger training sets.

\subsection{Case study 3: data heterogeneity}

\begin{figure*}[!b]
     \centering
     \includegraphics[width=1\linewidth]{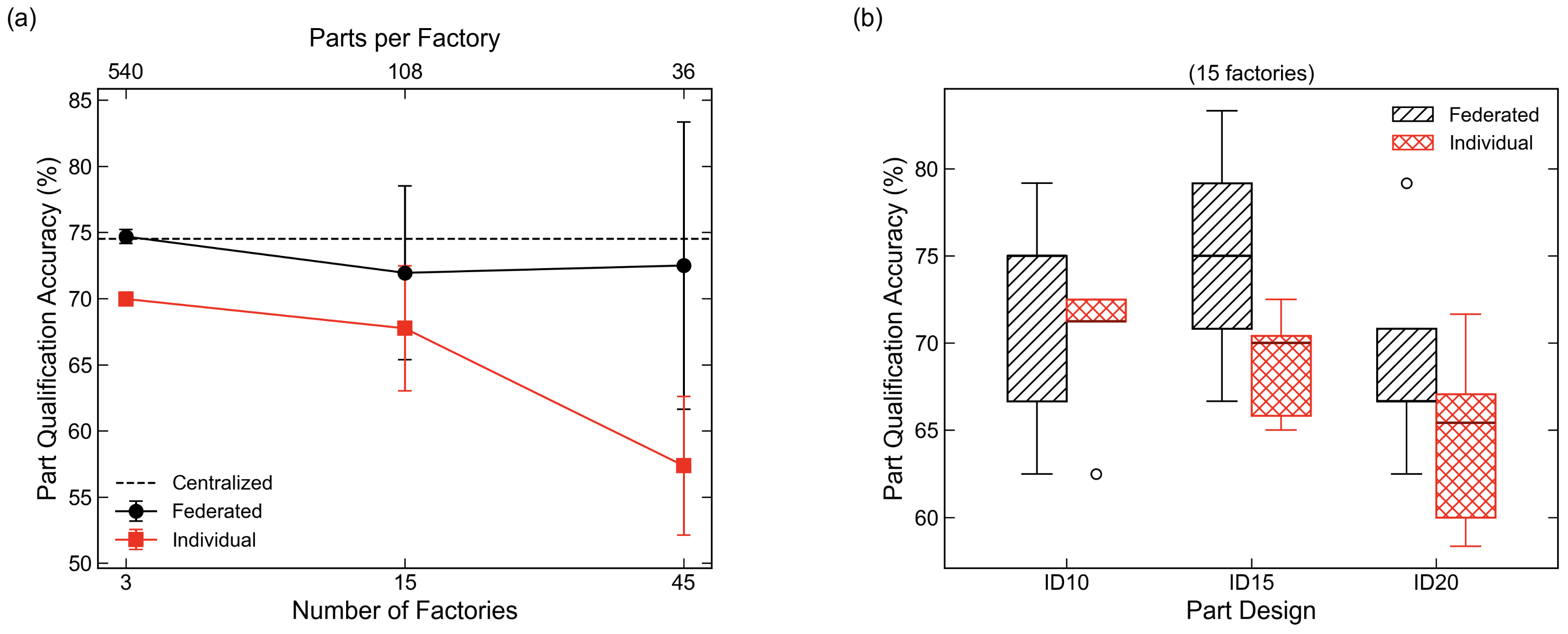}
     \caption{(a) Part qualification accuracy of FL, IL, and CL for increasing numbers of factories ($M = 3, 15, 45$) across three gear designs (T20ID10, T20ID15, T20ID20), with a fixed total of 1,620 samples. Error bars represent one standard deviation across factories. The dashed line indicates CL performance. (b) Per-design accuracy distributions for $M = 15$ factories.}
     \label{fig:data_heterogeneity_ab}
 \end{figure*}

The third case study explores (1) how differences in gear designs across factories affect FL performance, and (2) whether the collaboration structure among factories with multiple machines producing different gear designs matters for part qualification accuracy. 

For the first question, we consider three gear designs (T20ID10, T20ID15, T20ID20) with a fixed pool of 1{,}620 parts (540 per design), distributed across $M \in \{3, 15, 45\}$ factories, where each design is assigned to $M/3$ factories.  Figure~\ref{fig:data_heterogeneity_ab}(a) shows that FL accuracy remains near the CL benchmark across all configurations, ranging from approximately 72\% to 75\%, with only a slight decline at $M = 15$ before recovering at $M = 45$. IL accuracy starts below FL even at $M = 3$ and declines steadily with increasing fragmentation, falling to approximately 58\% at $M = 45$ compared to 73\% for FL. Figure~\ref{fig:data_heterogeneity_ab}(b) compares factory-level accuracy by gear design at $M = 15$. FL outperforms IL across all three designs, with the largest advantage observed for ID15 and the smallest for ID10. The variable FL benefit across designs suggests that the degree to which cross-design collaboration is helpful depends on the specific part geometries involved.

\begin{figure}[ht]
    \centering
    \includegraphics[width=0.8\linewidth]{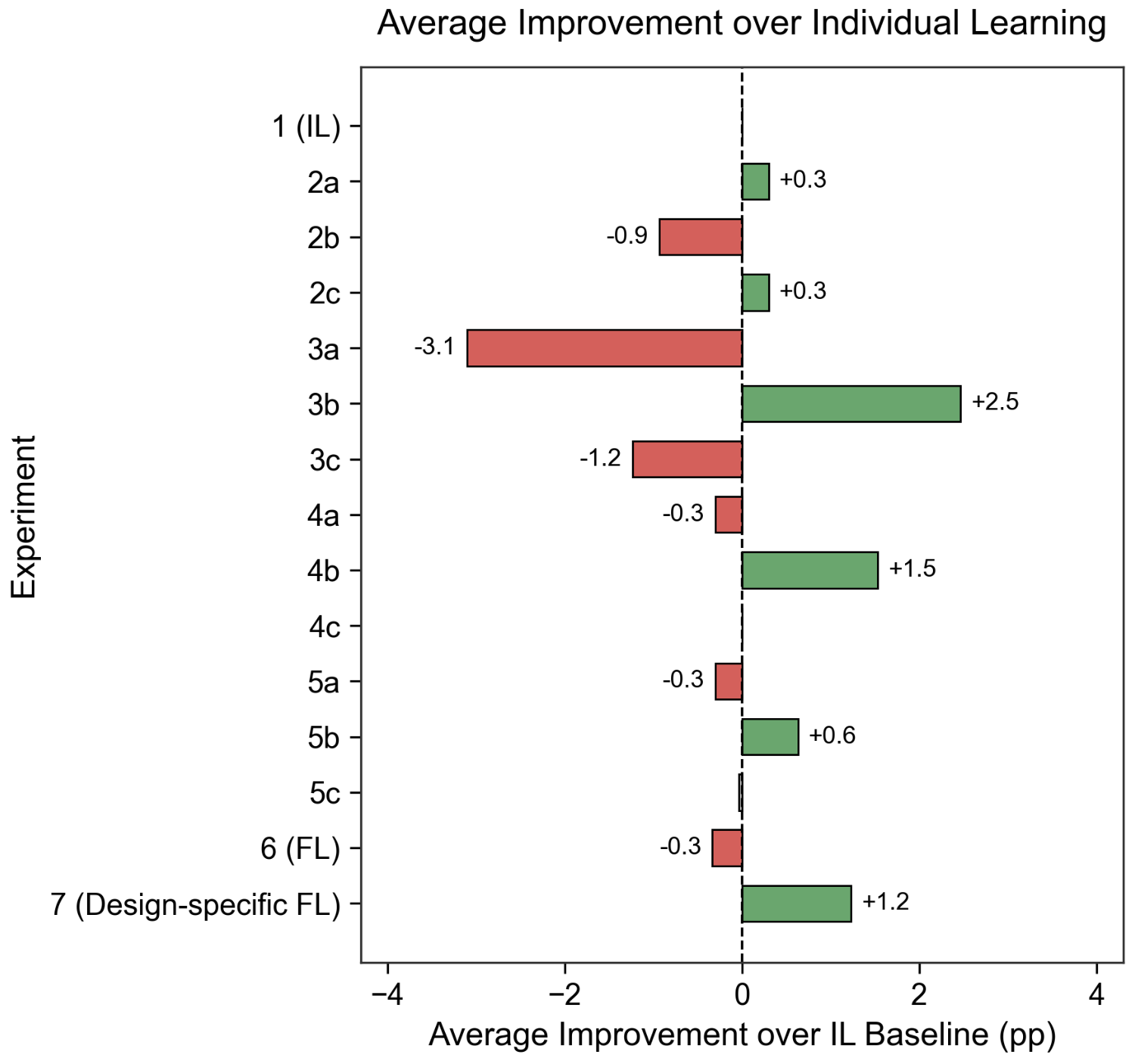}
    \caption{Average factory-level differences in part qualification accuracy relative to individual learning (IL) under different federated learning (FL) collaboration configurations. Three factories, each operating three machines producing gear designs T20ID10, T20ID15, and T20ID20, are considered. The dataset comprises 1,620 gear parts with 540 per design. Experiments 2-5 evaluate different subsets of collaborating machines, Experiment 6 uses a single federation across all nine machines, and Experiment 7 uses three separate design-specific federations. FL was trained for 50 communication rounds with 3 local epochs per round, while IL was trained for 150 epochs. Bars indicate average differences in factory-level test accuracy relative to the IL baseline, measured in percentage points. Positive values indicate improvements; negative values indicate reductions.}
    \label{fig:data_heterogeneity_bar}
\end{figure}

For the second question, we consider three factories each operating three machines, where each machine produces one of the three gear designs, yielding nine machines in total. Each machine has 180 gear parts, for a total of 1,620 parts. We evaluate seven collaboration configurations including IL, collaborations between two of the three factories, a single federation of all nine machines, and three separate design-specific federations. Table~\ref{tab:collaboration} summarizes all seven configurations and the corresponding factory-level classification accuracies. Figure~\ref{fig:data_heterogeneity_bar} compares the average improvement in classification accuracy over the IL baseline (Experiment 1) for each configuration.

Under IL (Experiment 1), the average classification accuracy across factories is 72.5\%. Within-factory collaborations (Experiments 2a--2c), in which the three machines of a single factory federate across gear designs, yield small and mixed changes of $+0.3$, $-0.9$, and $+0.3$ percentage points, respectively. Among the two-factory collaboration configurations (Experiments 3a--3c), outcomes vary substantially: Experiment 3b, in which Factories 1 and 3 collaborate while Factory 2 trains independently, yields the largest average improvement of $+2.5$ percentage points, whereas Experiments 3a and 3c reduce the average accuracy by 3.1 and 1.2 percentage points, respectively. This variability suggests that the benefit of cross-factory collaboration depends strongly on the specific combination of participating factories. Among the design-based collaboration configurations (Experiments 4--5), Experiment 4b, which groups ID15 machines across all three factories, achieves an average improvement of $+1.5$ percentage points, although Factory 1 declines by 2.8 percentage points; the remaining configurations yield changes between $-0.3$ and $+0.6$ percentage points.

Combining all nine machines into a single global federation (Experiment 6) decreases average accuracy by $0.3$ percentage points relative to IL, despite maximizing the amount of collaborative data. By contrast, organizing the nine machines into three design-specific federations (Experiment 7) achieves an average improvement of $+1.2$ percentage points over IL. These results indicate that greater participation in a federation does not necessarily improve classification performance under design heterogeneity. Rather, organizing federated collaborations by part design similarity  (i.e., Experiment 7) leads to more consistent improvements than indiscriminate pooling of all available machines.

\begin{table*}[ht]
\centering
\begin{threeparttable}
\captionsetup{skip=2pt}
\caption{Factory-wise part qualification accuracy under different FL
collaboration configurations. Three factories each operate three machines
producing gear designs T20ID10, T20ID15, and T20ID20 (1,620 parts total;
540 per design). $\checkmark$ indicates FL participation; $\times$
indicates IL. Experiment 6 includes all nine machines in a single
federation; Experiment 7 uses three design-specific federations (denoted
by subscripts). Accuracy is reported in \%; differences relative to the
IL baseline are in percentage points.}
\label{tab:collaboration}
\footnotesize
\setlength{\tabcolsep}{0pt}
\begin{tabular*}{\linewidth}{@{\extracolsep{\fill}} c ccc ccc ccc ccc ccc}
\hline
\multirow{2}{*}{\textbf{Exp}} &
\multicolumn{3}{c}{\textbf{Factory 1}} &
\multicolumn{3}{c}{\textbf{Factory 2}} &
\multicolumn{3}{c}{\textbf{Factory 3}} &
\multicolumn{3}{c}{\textbf{Accuracy (\%)}} &
\multicolumn{3}{c}{\textbf{$\Delta$ vs.\ IL (pp)}} \\
\cmidrule(lr){2-4}\cmidrule(lr){5-7}\cmidrule(lr){8-10}
\cmidrule(lr){11-13}\cmidrule(lr){14-16}
& ID10 & ID15 & ID20
& ID10 & ID15 & ID20
& ID10 & ID15 & ID20
& F1    & F2    & F3
& F1    & F2    & F3 \\
\hline
1  & $\times$ & $\times$ & $\times$ & $\times$ & $\times$ & $\times$ & $\times$ & $\times$ & $\times$ & 71.3 & 75.0 & 71.3 & \multicolumn{3}{c}{IL baseline} \\[2pt]
2a & $\checkmark$ & $\checkmark$ & $\checkmark$ & $\times$ & $\times$ & $\times$ & $\times$ & $\times$ & $\times$ & 72.2 & 75.0 & 71.3 & $+0.9$ & 0 & 0 \\
2b & $\times$ & $\times$ & $\times$ & $\checkmark$ & $\checkmark$ & $\checkmark$ & $\times$ & $\times$ & $\times$ & 71.3 & 72.2 & 71.3 & 0 & $-2.8$ & 0 \\
2c & $\times$ & $\times$ & $\times$ & $\times$ & $\times$ & $\times$ & $\checkmark$ & $\checkmark$ & $\checkmark$ & 71.3 & 75.0 & 72.2 & 0 & 0 & $+0.9$ \\[2pt]
3a & $\checkmark$ & $\checkmark$ & $\checkmark$ & $\checkmark$ & $\checkmark$ & $\checkmark$ & $\times$ & $\times$ & $\times$ & 67.6 & 69.4 & 71.3 & $-3.7$ & $-5.6$ & 0 \\
3b & $\checkmark$ & $\checkmark$ & $\checkmark$ & $\times$ & $\times$ & $\times$ & $\checkmark$ & $\checkmark$ & $\checkmark$ & 73.1 & 75.0 & 76.9 & $+1.9$ & 0 & $+5.6$ \\
3c & $\times$ & $\times$ & $\times$ & $\checkmark$ & $\checkmark$ & $\checkmark$ & $\checkmark$ & $\checkmark$ & $\checkmark$ & 71.3 & 69.4 & 73.1 & 0 & $-5.6$ & $+1.9$ \\[2pt]
4a & $\checkmark$ & $\times$ & $\times$ & $\checkmark$ & $\times$ & $\times$ & $\checkmark$ & $\times$ & $\times$ & 70.4 & 74.1 & 72.2 & $-0.9$ & $-0.9$ & $+0.9$ \\
4b & $\times$ & $\checkmark$ & $\times$ & $\times$ & $\checkmark$ & $\times$ & $\times$ & $\checkmark$ & $\times$ & 68.5 & 78.7 & 75.0 & $-2.8$ & $+3.7$ & $+3.7$ \\
4c & $\times$ & $\times$ & $\checkmark$ & $\times$ & $\times$ & $\checkmark$ & $\times$ & $\times$ & $\checkmark$ & 73.2 & 71.3 & 73.2 & $+1.8$ & $-3.7$ & $+1.9$ \\[2pt]
5a & $\checkmark$ & $\checkmark$ & $\times$ & $\checkmark$ & $\checkmark$ & $\times$ & $\checkmark$ & $\checkmark$ & $\times$ & 70.4 & 73.1 & 73.1 & $-0.9$ & $-1.9$ & $+1.9$ \\
5b & $\checkmark$ & $\times$ & $\checkmark$ & $\checkmark$ & $\times$ & $\checkmark$ & $\checkmark$ & $\times$ & $\checkmark$ & 74.1 & 74.1 & 71.3 & $+2.8$ & $-0.9$ & 0 \\
5c & $\times$ & $\checkmark$ & $\checkmark$ & $\times$ & $\checkmark$ & $\checkmark$ & $\times$ & $\checkmark$ & $\checkmark$ & 73.1 & 72.2 & 72.2 & $+1.9$ & $-2.8$ & $+0.9$ \\[2pt]
6  & $\checkmark$ & $\checkmark$ & $\checkmark$ & $\checkmark$ & $\checkmark$ & $\checkmark$ & $\checkmark$ & $\checkmark$ & $\checkmark$ & 75.9 & 69.4 & 71.3 & $+4.6$ & $-5.6$ & 0 \\[2pt]
7  & $\checkmark_1$ & $\checkmark_2$ & $\checkmark_3$ & $\checkmark_1$ & $\checkmark_2$ & $\checkmark_3$ & $\checkmark_1$ & $\checkmark_2$ & $\checkmark_3$ & 69.4 & 74.1 & 77.8 & $-1.9$ & $-0.9$ & $+6.5$ \\
\hline
\end{tabular*}
\begin{tablenotes}
\footnotesize
\item $\checkmark$ = participates in FL; $\times$ = individual learning (IL).
Subscripts in Experiment 7 denote separate design-specific federations.
F1, F2, F3 = Factory 1, Factory 2, Factory 3.
\end{tablenotes}
\end{threeparttable}
\end{table*}

\subsection{Discussion}

The case studies show that FL can mitigate the effects of data fragmentation on point cloud-based part qualification. As point cloud data are distributed across more factories, FL maintains relatively stable quality classification accuracy while IL accuracy declines. However, FL accuracy similarly declines as the total amount of point cloud data decreases, with variability increasing at smaller sample sizes. These results indicate that FL reduces the disadvantages of data being distributed across multiple factories, but collaborative training alone cannot fully compensate for insufficient point cloud data across the federation as a whole.

The multi-design experiments (Case 3) further indicate that FL performance is sensitive to gear design and collaboration structure. FL generally outperforms IL across factories producing different gear part designs, but the magnitude of improvement varies by design. Among the collaboration configurations evaluated, combining all participating machines into a single global federation does not yield the highest classification accuracy. Instead, selective cross-factory collaboration and design-specific federations both outperform the single global federation on average. These findings suggest that manufacturers should consider the similarity of their part designs when forming federated collaborations, rather than maximizing the number of participants.

Several limitations should be noted when interpreting these results. First, all experiments use synthetic gear data with balanced quality classes, whereas real-world factories may exhibit variation in measurement quality, defect frequencies, and production conditions that could affect FL performance in ways not captured here. Second, although the multi-design experiments introduce design heterogeneity across factories, differences in defect distributions across clients and local model drift during federated training are not explicitly examined. Third, while FL avoids pooling raw point cloud measurements, the exchange of model parameters does not fully guarantee data privacy, and potential information leakage through shared gradients or model updates warrants further investigation.

\section{Conclusion and Future Work}
\label{conclusion}

This study investigated the use of FL for 3D point cloud-based quality classification under different data distribution and collaboration conditions. The results show that FL can reduce the disadvantages of fragmented training data by enabling factories to learn collaboratively without pooling raw measurements. However, collaboration does not eliminate the dependence of classification performance on the total amount of available training data. Furthermore, the multi-design experiments show that collaboration structure affects classification accuracy, even when the same machines participate. In the evaluated configurations, selective and design-specific federations can outperform a single global federation, although the benefits vary across factories. These findings highlight the importance of jointly considering data availability and client heterogeneity when developing federated learning systems for manufacturing quality inspection.

Future work could investigate integrating synthetic data generation \cite{mei2026jmsreview} with FL to address data scarcity and heterogeneous defect distributions across manufacturing facilities. Local synthetic data generation methods could supplement underrepresented defect classes at individual factories, while federated training of generative models could enable factories to learn variations in part geometries and defect distributions without centralizing raw data. Future studies should also evaluate the proposed framework on real point cloud data under realistic production conditions, including class-imbalanced and non-IID data distributions. Clustered or personalized FL algorithms~\cite{mehta2023tii, tan2022towards} that dynamically group factories based on data similarity could further improve performance under design heterogeneity. Finally, potential privacy leakage~\cite{fu2026differentially}, computational cost, and communication overhead should be evaluated before industrial deployment.

\section*{Acknowledgments}

The authors would like to thank the University of Michigan's Great Lakes high-performance computing cluster for providing the computational resources used in this study. Yujing Yang gratefully acknowledges partial research funding from the Michigan Institute for Data and AI in Society (MIDAS). Ruo-Syuan Mei gratefully acknowledges financial support from the Rackham Graduate School at the University of Michigan through the Rackham Predoctoral Fellowship.

\bibliography{ref}  
\end{document}